\RequirePackage[T1]{fontenc}
\documentclass[letterpaper,10pt,conference]{ieeeconf}

\IEEEoverridecommandlockouts
\usepackage{amsmath}
\usepackage{amssymb}
\usepackage{balance}
\usepackage{booktabs}
\usepackage{cite}
\usepackage{graphicx}
\usepackage{microtype}
\usepackage{subcaption}
\usepackage{xcolor}
\usepackage{colortbl}
\usepackage{url}
\usepackage[hidelinks]{hyperref}

\newcommand{\nvblox}{nvblox}

\title{\LARGE \bf
SceneFields: Fast Scene Representation for Robotic Manipulation
}

\author{%
\authorblockN{Balakumar Sundaralingam\qquad
Adithyavairavan Murali\qquad Stan Birchfield\\[3pt]}
\authorblockA{\includegraphics[width=20mm]{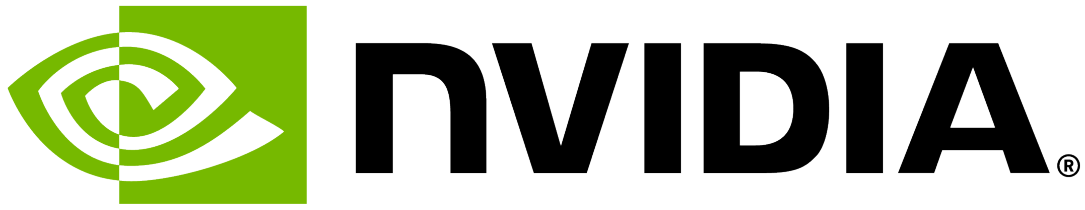}}}

\makeatletter
\IEEEaftertitletext{%
  \begin{minipage}{\textwidth}
      \centering
  \includegraphics[width=\textwidth]{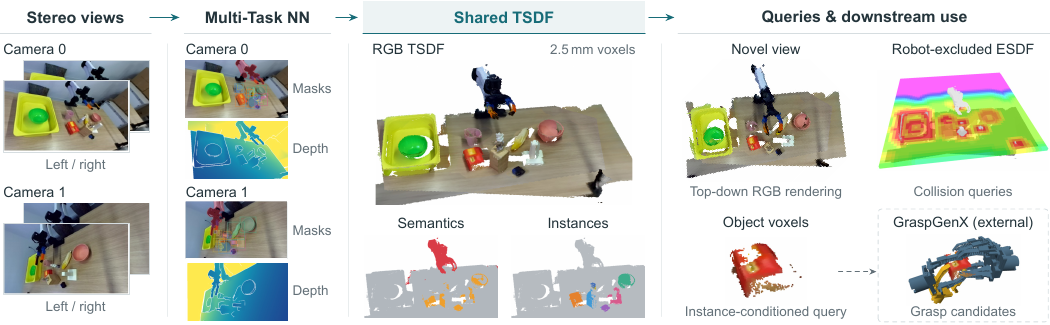}
  \captionof{figure}{Our perception pipeline shares image features across
  stereo depth, detection, and segmentation, then integrates their predictions
  into a TSDF that supplies object points for grasping and an independently
  resolved collision field for motion planning.}
  \label{fig:hero}

  \end{minipage}
  \vspace{0.6em}
}
\makeatother

\begin{document}

\raggedbottom

\maketitle
\thispagestyle{empty}
\pagestyle{empty}

\begin{abstract}
Robotic manipulation needs low-latency perception that provides detailed
object geometry for contact-rich tasks and collision fields for motion
planning. We present SceneFields, which combines a unified perception
network with a shared geometric map. A compact network with 12 million
parameters, trained from scratch using commercially usable data, jointly
estimates stereo depth, detects objects, and segments objects and the robot.
These predictions are fused across views and time into a sparse,
instance-labeled truncated signed distance field (TSDF). The shared map
provides object point clouds for grasp generation and task-conditioned
Euclidean signed distance fields (ESDFs) for motion planning. Choosing TSDF
and ESDF resolutions independently preserves fine object geometry while
controlling collision-field update cost. At $848\times480$, joint network
inference takes a median of 4.12\,ms on an RTX 5090, comparable to LAS2-H's
stereo estimation alone. At matched 5\,mm TSDF and ESDF resolutions, mapping
is $3.6\times$ faster than \nvblox{}. Fine TSDF samples achieve grasp scores
close to depth-cloud inputs. We demonstrate the integrated pipeline in
real-robot pick-and-drop tasks, with an average latency of 9.73\,ms from
available stereo images to a collision distance field on an RTX 6000 Ada.
Project website: \url{https://research.nvidia.com/labs/lpr/scenefields/}.

\par
\end{abstract}

\section{Introduction}
\label{sec:introduction}
A robot picking from clutter needs reliable, low-latency perception.
The perception system must turn sensor observations into outputs the
robot can act on, including object geometry, candidate grasp poses,
and task-conditioned signed distance fields for motion planning.
Manipulation perception systems are often assembled from separate
pretrained models. A stereo model such as FoundationStereo estimates
depth~\cite{foundationstereo}, an object detector such as Grounding DINO
locates objects~\cite{groundingdino}, and a promptable model such as SAM or
EfficientSAM uses those detections to produce object masks~\cite{sam,efficientsam}.
The robot itself is often masked using geometric self-filtering, which
uses the robot's known shape and current joint configuration to identify
its pixels in the depth image~\cite{moveit_self_filter,curobo_robot_segmenter}.

Running these models alongside other robot modules places substantial
demands on compute and memory, making low-latency perception harder to
achieve. Many pretrained models also use substantial capacity
to support broad vision applications. Smaller models tailored to picking
could reduce the cost of each output, but would still process the same
images independently. Work such as C-RADIO~\cite{cradiov4} and
DINOv2~\cite{dinov2} shows that a single visual backbone can support
multiple downstream tasks. Our approach, SceneFields, builds on this
principle by training one compact network to estimate depth, detect
objects, and segment objects and the robot.

To use these predictions for picking, we need object point clouds for
grasp generation~\cite{graspgenx2026} and Euclidean signed distance fields
(ESDFs) for motion planning~\cite{oleynikova2017voxblox,nvblox}.
Maintaining object point clouds alongside a separate coarse mapper would
create two reconstructions from the same observations. SceneFields instead
fuses depth and instance predictions across cameras and time into a
shared sparse truncated signed distance field
(TSDF)~\cite{KinectFusion2011,niessner2013real} at sub-centimeter resolution.
From this map, we extract object surfaces for grasping and use the stored
labels to select which geometry contributes to each planning field.
We choose the distance-field resolution independently of the surface
resolution, allowing coarser, faster field updates while retaining fine
object geometry for grasping (Fig.~\ref{fig:hero}).

Our contributions are:
\begin{enumerate}
    \item \textbf{Unified neural perception.}
    We train a compact network with 12 million parameters from scratch
    using commercially usable training data. A shared image backbone
    supports stereo depth estimation, object detection, and object and
    robot segmentation. Joint inference takes a median of 4.12\,ms for
    an $848\times480$ stereo pair on an RTX~5090.

    \item \textbf{A shared map for grasping and motion planning.}
    We develop a GPU mapper that provides object point clouds and
    task-conditioned ESDFs from one fine, instance-labeled TSDF.
    At matched 5\,mm TSDF and ESDF resolutions, mapping is $3.6\times$
    faster than \nvblox{}. Independent resolutions let us retain 5\,mm
    TSDF geometry for grasping while using a coarser 30\,mm ESDF for
    motion planning, achieving a median depth-to-ESDF latency of 0.35\,ms.
\end{enumerate}

\section{Related Work}
\label{sec:related_work}

\subsection{Shared Neural Perception}

Pretrained visual backbones provide reusable features for a range of
perception tasks. DINOv3 learns a common visual representation that supports
tasks such as depth estimation and segmentation~\cite{dinov3}, while
C-RADIOv4 consolidates semantic and spatial capabilities by distilling
SigLIP2, DINOv3, and SAM3 into one encoder~\cite{cradiov4}. SceneFields
applies this principle in a compact network that jointly estimates stereo
depth, detects objects, and segments objects and the robot. We evaluate
its prediction accuracy and the latency of producing these outputs
together.

FoundationStereo improves stereo generalization through foundation-model
features and diverse synthetic training~\cite{foundationstereo}, while
Fast FoundationStereo and Lite Any Stereo V2 (LAS2) pursue lower inference
costs through efficient architectures~\cite{fastfoundationstereo,las2}.
LAS2 achieves strong accuracy using a broad training mixture that includes
datasets restricted to non-commercial or research use. To support
commercial deployment, we adopt LAS2's stereo architecture within
SceneFields and train the model from scratch using
TartanAir~\cite{tartanair} and synthetic scenes generated in Isaac Sim
with CC~BY~4.0 assets selected from Objaverse~\cite{objaverse}. The stereo
branch shares its image backbone with object detection and object and
robot segmentation.

Instance segmentation methods such as Mask R-CNN share a backbone between
object detection and mask prediction~\cite{maskrcnn}. Promptable models
such as SAM and EfficientSAM3 reuse an image embedding to predict masks
from points or bounding boxes~\cite{sam,efficientsam3}. SceneFields uses
detected object boxes to guide mask decoding from the same backbone
features used for stereo estimation and object detection, producing
object masks without a separate segmentation encoder.

Geometric self-filtering methods, such as those in MoveIt and cuRobo, use
the robot's known geometry and joint configuration to remove robot points
from depth observations~\cite{moveit_self_filter,curobo_robot_segmenter}.
Depth errors on reflective robot surfaces can place robot points outside
the filter volume, leaving residual points that appear as obstacles.
Nearby obstacles within the filter volume or its padding can also be
incorrectly removed. By predicting robot masks in RGB using the shared
image features, SceneFields addresses these depth-dependent filtering
failures. When calibration is available, projected robot spheres can
define a region of interest and condition the mask decoder, providing a
geometric prior rather than determining which depth points are removed.
The image-only masks can also support initial camera-robot
calibration~\cite{schmidt2015dart}.

\subsection{Scene Mapping}

TSDF mapping provides a common foundation for surface reconstruction and
collision checking. KinectFusion fuses depth into a dense voxel grid,
while voxel hashing stores blocks sparsely so the map can grow with the
observed scene \cite{KinectFusion2011,niessner2013real}. Voxblox extends
this representation with incremental ESDF updates for collision checking;
\nvblox{} accelerates both fusion and distance-field updates on the GPU,
maintaining the ESDF at the same voxel resolution as the TSDF
\cite{oleynikova2017voxblox,nvblox}.

Adding semantic labels and instance identities to geometric maps allows
queries to select individual objects or exclude robot geometry.
SemanticFusion fuses class predictions across views, while PanopticFusion
associates individual objects and stores their identities in a hashed
TSDF~\cite{semanticfusion,panopticfusion}. These methods establish how
semantic information can be fused with geometry, with ConceptFusion and
Open-Fusion supporting broader open-vocabulary queries through learned
features~\cite{conceptfusion,openfusion}. Our goal is to use the masks
already produced by the shared network to maintain fine object geometry
and generate task-conditioned collision fields with low latency. We
therefore integrate these observations directly into a map designed
around grasping and motion planning.

Like \nvblox{}, SceneFields integrates observations on the GPU, but focuses
on keeping mapping efficient at millimeter TSDF resolutions. Given
calibrated cameras and known poses, we gather observations across cameras
before updating each voxel once, avoiding repeated geometry writes.
We use FP16 rather than \nvblox{}'s FP32 for geometry storage to reduce
memory use. The map also retains semantic labels
and instance identities, allowing us to extract individual object
surfaces for grasping and select which geometry contributes to each
collision field. To preserve fine surface detail while controlling
collision-field cost, we recompute each ESDF over a bounded workspace
using the parallel banding algorithm (PBA+)~\cite{cao2010parallel}, at a
resolution chosen independently of the TSDF.

\section{Approach}
\label{sec:method}

SceneFields takes calibrated stereo images, known camera poses, and robot
joint states as input. A shared network estimates depth, detects objects,
and predicts object and robot masks. We associate object observations
across cameras and time, then integrate depth, semantic labels, and
instance identities into a sparse TSDF. Queries on this shared map
provide object point clouds for grasp generation and task-conditioned
ESDFs for motion planning, with the ESDF resolution chosen independently
of the TSDF resolution.
We first describe the shared perception network, then how its predictions
are integrated into the scene map, and finally how the map supplies
object surfaces and collision fields for grasping and motion planning.

\subsection{Shared Neural Perception}
\label{sec:neural-perception}

One backbone encodes both rectified images in a single batch. Features
from both views support stereo matching, while left-view features are
reused for object detection and object and robot mask prediction. The
stereo branch matches features across three scales, aggregates matching
costs, and refines disparity with two recurrent updates before learned
upsampling. This branch follows the design of Lite Any Stereo V2
(LAS2)~\cite{las2}. We convert valid disparity $d$ to metric depth
$z=f_xb/d$ using the camera focal length $f_x$ and stereo baseline $b$.

For object detection and segmentation, we combine left-view backbone
features with a shallow RGB pyramid. A center-based detector ranks local
heatmap peaks and predicts a bounding box for each selected
center~\cite{centernet}. A region-of-interest decoder then uses the
features within each selected box to predict a $56\times56$ object
mask~\cite{maskrcnn}.

\begin{figure}[!t]
  \centering
  \includegraphics[width=\columnwidth]{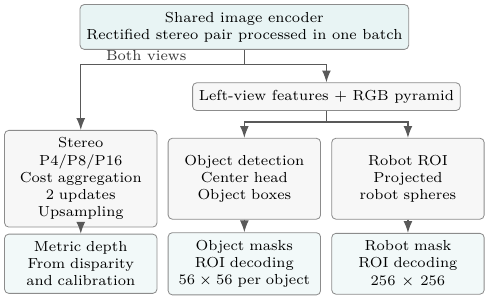}
  \caption{Shared neural perception in SceneFields. A single image encoder
  supports stereo depth estimation, object detection, and object and robot
  segmentation. The stereo branch uses features from both views, while
  detection and segmentation combine left-view features with a shallow RGB
  pyramid. Detected boxes guide object mask decoding. Projected collision
  spheres identify the controlled robot and condition its mask prediction.}
  \label{fig:neural-architecture}
\end{figure}

The robot decoder uses shared RGB features to predict a $256\times256$
mask without relying on estimated depth. During task execution, we use
joint states and camera-robot calibration to project the controlled
robot's collision spheres into the image. This geometric prior defines
the region of interest and conditions the decoder, specifying which
robot to segment when other robots are visible. The branch also supports
image-only mask prediction for initial camera-robot
calibration~\cite{schmidt2015dart}.
Figure~\ref{fig:neural-architecture} shows how the stereo and mask
branches share the encoder.

Before fusion, we associate object observations across cameras and time.
We combine appearance descriptors pooled within each mask with image
geometry for temporal tracking, while calibrated mask reprojection
provides an additional cue across cameras. A persistent registry assigns
a common instance identity to matched observations, allowing their depth
and labels to accumulate under the same object in the shared TSDF.

We train SceneFields in stages because we found convergence to low stereo
errors sensitive to the training procedure. We first train the stereo
model from scratch. Separately, we train an auxiliary backbone to match
C-RADIOv4~\cite{cradiov4} features at $1/4$, $1/8$, and $1/16$ image
resolution, then train object detection and segmentation heads and robot
segmentation heads on this backbone. We next learn adapters that map
stereo backbone features to the representation expected by these heads,
followed by fine-tuning the heads on the adapted features. At inference,
the stereo backbone supplies features for all tasks through one shared
image encoder.

\begin{figure}[!t]
  \centering
  \includegraphics[width=\columnwidth]{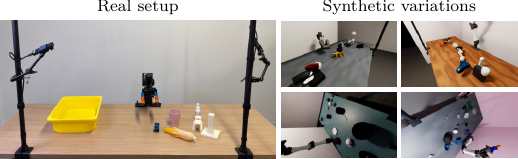}
  \caption{Synthetic training scenes generated in NVIDIA Isaac Sim model the
  real robot and stereo-camera setup (left). The examples on the right vary
  object placement, appearance, lighting, and robot pose to adapt the shared
  perception network to the manipulation workspace.}
  \label{fig:synthetic-examples}
\end{figure}

We use commercially usable data for each training stage. For C-RADIOv4
feature matching, we use a subset of images from NVIDIA's
NV-CC-Img-Text-Dataset~\cite{cradiov4_modelcard}. Stereo training combines
TartanAir~\cite{tartanair} with synthetic stereo data. We generate
manipulation scenes in Isaac Sim using 800 CC~BY~4.0 Sketchfab objects
selected from Objaverse~\cite{objaverse}, varying object placement,
appearance, lighting, and robot poses
(Fig.~\ref{fig:synthetic-examples}). These rendered scenes provide
ground-truth disparity, bounding boxes, and instance masks for stereo,
detection, and segmentation supervision. Recorded stereo pairs provide
additional disparity supervision through automatically generated
pseudo-labels.

\begin{figure*}[!t]
  \centering
  \includegraphics[width=\textwidth]{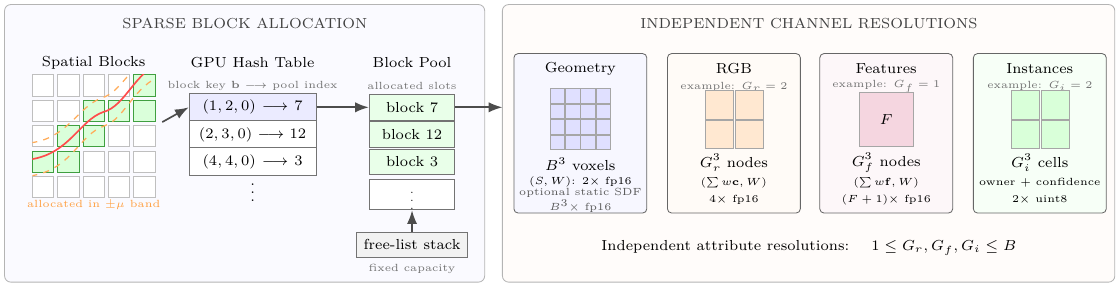}
  \caption{Sparse scene storage. Left: depth rays identify blocks near observed
  surfaces, and a GPU hash table maps their coordinates to an allocated block
  pool. Right: geometry, color, semantic features, and instance ownership
  occupy separate grids within each block, allowing attribute resolution to
  change independently of surface resolution.}
  \label{fig:block-sparse-storage}
\end{figure*}

\begin{figure}[!t]
  \centering
  \includegraphics[width=\columnwidth]{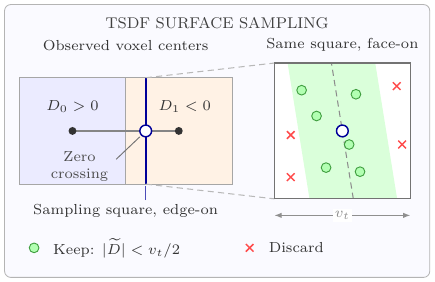}
  \caption{TSDF surface sampling. Points are sampled uniformly from a square
  centered at a zero crossing (left). The enlarged view (right) shows
  candidates retained within the shaded SDF band, $|D|<v_t/2$.
  Geometry and band are schematic.}
  \label{fig:surface-sampling}
\end{figure}

\subsection{Multi-View TSDF Integration}
\label{sec:sparse-tsdf}

We store the scene in sparse blocks of $B^3$ geometry voxels, each with
edge length $v_t$. A GPU hash table maps block coordinates to storage in a
fixed-capacity pool \cite{niessner2013real}. Each geometry voxel stores a
half-precision signed-distance sum $S$ and weight $W$, giving the TSDF value
$D=S/W$ when its weight exceeds an observation threshold. Color, semantic
features, and instance ownership occupy separate grids within the same
blocks (Fig.~\ref{fig:block-sparse-storage}). We choose their resolutions
independently, allowing coarser attribute storage without sacrificing
surface detail.

Before integration, we blend current and previously filtered depth values
at pixels where the change is within a threshold.
We first allocate voxel blocks around observed surfaces, using depth rays
to identify blocks within the TSDF truncation band
(Fig.~\ref{fig:block-sparse-storage}, left). We then assign each
voxel in the active blocks to a GPU thread, which gathers valid observations
across cameras and accumulates their contributions locally. Each thread
updates its voxel's stored geometry once, avoiding repeated per-camera
writes and cross-camera atomic updates. Color, semantic features, and
instance identities share these blocks but use separate storage and update
rules.

For each active voxel, its GPU thread projects the center $\mathbf{x}$ into
every camera and compares the camera-frame depth $\rho_i(\mathbf{x})$ with
the observed depth $z_i$ at the voxel's projected pixel in camera $i$.
Their difference, $d_i=z_i-\rho_i(\mathbf{x})$,
gives a projective signed-distance observation. Invalid measurements and
observations more than the truncation distance $\mu$ behind the measured
surface are discarded. The accepted observations contribute to the update:
\begin{equation}
 S\leftarrow S+\sum_iw_i\min(d_i,\mu),\qquad
 W\leftarrow W+\sum_iw_i.
 \label{eq:tsdf-fusion}
\end{equation}
Each weight $w_i=\max(f_{x,i}f_{y,i}v_t^2/\rho_i(\mathbf{x})^2,1)$ scales
with the voxel's projected pixel area, with a minimum of one. Here,
$f_{x,i}$ and $f_{y,i}$ are camera $i$'s horizontal and vertical focal
lengths in pixels. The thread
accumulates these contributions in FP32 registers and updates the stored
FP16 pair once after processing all cameras.

On the separate attribute grids shown in Fig.~\ref{fig:block-sparse-storage}
(right), color and semantic features are integrated as weighted averages,
accepting only valid observations with $|d_i|\leq\mu$. When accumulated
weights exceed a cap, sums and weights are rescaled together to preserve
their means. Instance identities use categorical voting because averaging
numeric IDs has no meaningful interpretation. Votes across cameras reinforce
or challenge the stored identity through a confidence counter, while
consistent background observations can clear it. Each instance cell stores
an 8-bit identity and an 8-bit confidence, with zero reserved for background.
These identities support object-specific surface queries and exclusion of
robot geometry from collision fields.

To keep the map responsive to scene changes, accumulated evidence is
decayed before new observations are integrated:
\begin{equation}
 \beta_b=\alpha_t\alpha_f^{\mathbb{I}[b\in\mathcal{V}_t]},
 \qquad (S,W)\leftarrow\beta_b(S,W),
 \label{eq:decay}
\end{equation}
Here, $\alpha_t$ controls decay across all blocks, while $\alpha_f$ applies
additional decay to blocks within the current camera frusta $\mathcal{V}_t$.
Scaling both $S$ and $W$ preserves the estimated distance while reducing the
influence of older observations. Color and feature sums and weights decay
similarly. Blocks with insufficient evidence are recycled, and stored
instance ownership is cleared before an instance slot is reassigned.
Because decay uses frustum membership rather than depth-tested visibility,
occluded surfaces can also lose evidence.

\begin{figure*}[!t]
  \centering
  \includegraphics[width=0.92\textwidth]{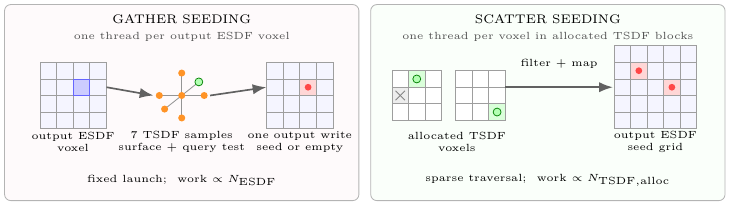}
  \caption{Task-conditioned ESDF seeding. Gather (left) queries the TSDF at
  each ESDF cell's center and six face centers. Scatter (right) visits
  allocated TSDF voxels and marks the corresponding ESDF cells. Both filter
  geometry by semantic label or instance identity before marking cells as
  seeds for distance propagation. Gather's work scales with the ESDF grid
  size, while scatter's scales with the number of allocated TSDF voxels.}
  \label{fig:esdf-seeding}
\end{figure*}

\subsection{Surface Sampling and Collision Queries}
\label{sec:feature-queries}

Grasping and collision checking use different subsets of the same scene
geometry.
A grasp query selects the target object's surface, while a collision query
excludes robot geometry and, when appropriate, the target object. We express
this selection through a predicate $g(\mathbf{x})$ on semantic labels or
instance identities. Include queries retain geometry satisfying $g$, and
exclude queries retain its complement. Selection happens at query time, so
each task can access the geometry it needs without changing the stored map.

Learned grasp pose generation methods, such as GraspGen-X~\cite{graspgenx2026},
6-DOF GraspNet~\cite{mousavian2019graspnet}, and AnyGrasp~\cite{fang2023anygrasp},
take point clouds as input. Voxel centers alone limit point density to the
TSDF grid resolution, so we sample around observed zero crossings without
extracting a mesh (Fig.~\ref{fig:surface-sampling}). Each crossing is located
by linear interpolation between adjacent observed voxels with opposite
signed distances. A square of side $v_t$ is centered there, perpendicular
to the line joining the voxel centers. We select squares uniformly and draw
candidate points uniformly within them. For each candidate, we evaluate the
signed distance using weighted trilinear interpolation over observed
corners, retaining points with $|D|<v_t/2$. Candidates without observed
support or outside this band are discarded without resampling.

For collision checking, we build a dense ESDF over a bounded workspace,
choosing its voxel size $v_e$ independently of the TSDF voxel size $v_t$.
A coarser ESDF reduces computation while grasp sampling retains fine surface
geometry. The first step identifies cells that will act as distance sources,
called seeds. We explore two approaches whose relative cost depends on the
ESDF grid size and the amount of allocated TSDF geometry
(Fig.~\ref{fig:esdf-seeding}).
Gather starts from each ESDF cell and queries the TSDF at its center and six
face centers to find qualifying geometry. Its work scales with the ESDF
grid size, favoring coarse output grids even when the TSDF is densely mapped.
Scatter instead visits allocated TSDF samples and marks the ESDF cells
containing qualifying geometry. It can be cheaper when the TSDF occupies
only a small part of the workspace, but finer TSDF resolution increases its
work and can cause many samples to write to the same ESDF cell. Both apply
the geometry selection predicate and accept samples near the surface
($|D|\leq0.9v_t$) or at the negative truncation boundary. Gather's
probes can miss fine structures or thicken the seeded surface when the ESDF
is much coarser than the TSDF. Scatter considers every qualifying stored
TSDF sample, avoiding gaps caused by gather's sparse probes.

The parallel banding algorithm (PBA+) propagates seed locations through the
ESDF grid to compute each cell's distance to its nearest seed
\cite{cao2010parallel,maurer2003linear}. For cell index $\mathbf{j}$ and seed
set $\mathcal{S}$, the unsigned distance is
\begin{equation}
 U(\mathbf{j})=v_e\min_{\mathbf{s}\in\mathcal{S}}
                  \|\mathbf{j}-\mathbf{s}\|_2.
\end{equation}
The distance transform computes exact distances to the seed locations, with
discretization and seed selection introducing error relative to the original
surface. We use the selected TSDF geometry to assign the sign, leaving
distances positive wherever TSDF observations are unavailable. Cells without
a propagated seed receive a large positive value. Under this convention,
unknown space is treated as free during collision checking.

\section{Experiments}
\label{sec:experiments}

We evaluate whether SceneFields can provide useful outputs for grasping and
motion planning while keeping perception and mapping latency low. We first
measure the shared network's prediction accuracy and joint inference time.
We then evaluate collision-field accuracy and update cost, followed by how
the map's surface resolution affects object geometry and grasp prediction.
Finally, we demonstrate the integrated system in real-robot pick-and-drop
tasks.

\subsection{Shared Perception Quality and Runtime}
\label{sec:synthetic_perception_results}

We evaluate stereo depth, object detection, and object and robot
segmentation on 500 synthetic scenes, divided equally among tabletop
clutter, bin clutter, tabletop grasps, and bin grasps. Two stereo rigs
provide 1,000 image pairs, with 3,793 object and 500 robot annotations in
the left images.

\begin{figure}[!t]
\centering
\includegraphics[width=\columnwidth]{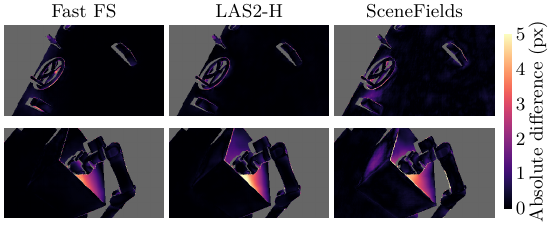}
\\[-2pt]{\scriptsize (a) Synthetic disparity error}\par\smallskip
\includegraphics[width=\columnwidth]{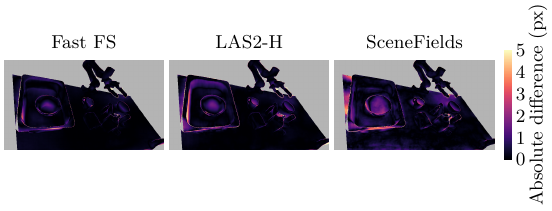}
\\[-2pt]{\scriptsize (b) Real disparity disagreement}\par
\caption{Qualitative stereo comparison at $848\times480$. Absolute
disparity differences are shown against (a) rendered ground truth for
tabletop clutter and a bin grasp, and (b) a fixed FoundationStereo
reference for a real workspace. Differences are measured in original-image
pixels and displayed on a common scale capped at 5\,px. Gray marks
excluded pixels.}
\label{fig:synthetic_stereo_comparison}
\label{fig:real_stereo_comparison}
\end{figure}

\paragraph{Stereo depth}
SceneFields combines stereo depth, object detection, and object and robot
segmentation in a compact 12-million-parameter network, achieving 5.54\,mm
mean synthetic depth error (Table~\ref{tab:synthetic_stereo}). This places
it within 2.07\,mm of the larger Fast FoundationStereo
model~\cite{fastfoundationstereo} and 1.37\,mm of LAS2-H~\cite{las2}.
SceneFields reaches this accuracy using commercially usable training data,
whereas LAS2-H's training mixture also includes research-only and
non-commercial datasets. On the real workspace sequence, mean depth
disagreement with the FoundationStereo reference~\cite{foundationstereo}
is 9.17\,mm, compared with 6.87\,mm for LAS2-H.

\begin{table}[t]
\centering
\caption{Stereo estimation error at $848\times480$. Synthetic results use
rendered ground truth; real-workspace results measure disagreement with a
fixed FoundationStereo (FS) reference. Lower is better. Bold marks the best
result among Fast FS, LAS2-H, and SceneFields.}
\label{tab:synthetic_stereo}
\label{tab:real_stereo_agreement}
\small
\fontfamily{lmr}\selectfont
\setlength{\tabcolsep}{3pt}
\begin{tabular*}{\columnwidth}{@{\extracolsep{\fill}}l>{\columncolor{gray!15}}rrrr@{}}
\toprule
Dataset / metric & FS & Fast FS & LAS2-H & Ours \\
\midrule
\multicolumn{5}{@{}l}{Synthetic: error vs. ground truth} \\
Disparity EPE (px) & 0.073 & \textbf{0.123} & 0.161 & 0.214 \\
Error $>3$ px (\%) & 0.207 & \textbf{0.464} & 0.607 & 0.535 \\
Depth MAE (mm) & 2.00 & \textbf{3.47} & 4.17 & 5.54 \\
\midrule
\multicolumn{5}{@{}l}{Real workspace: MAE vs. FS} \\
Disparity MAE (px) & -- & \textbf{0.226} & 0.290 & 0.401 \\
Depth MAE (mm) & -- & \textbf{5.40} & 6.87 & 9.17 \\
\bottomrule
\end{tabular*}
\end{table}

SceneFields achieves lower latency than standalone LAS2-H and Fast
FoundationStereo across all tested resolutions and batch sizes, while also
producing object detections and object and robot mask logits
(Table~\ref{tab:stereo_latency}). At $848\times480$ and batch size one,
joint inference takes 4.12\,ms, compared with 4.38\,ms for LAS2-H and
18.91\,ms for Fast FoundationStereo to predict disparity alone. All neural
inference benchmarks use TensorRT 10.13.3.9 on an RTX 5090 with GPU-resident
inputs. We use 100 warm-up and 500 timed CUDA Graph replays, except for
FoundationStereo, which uses 20 and 100, respectively. LAS2-H uses FP16,
and Fast FoundationStereo keeps selected operations in FP32.
FoundationStereo uses FP32 with TF32 enabled because FP16 increased
disparity error. Its $1280\times720$ batch-two export computes groupwise
correlations in chunks to fit GPU memory.

\begin{table}[t]
\centering
\caption{Stereo inference latency. Median GPU latency (ms) on RTX 5090
using TensorRT. SceneFields includes stereo estimation, object detection,
and mask decoding; baseline timings cover stereo estimation alone. Batch
size counts stereo pairs processed together. Bold marks the lowest latency
for each configuration.}
\label{tab:stereo_latency}
\small
\setlength{\tabcolsep}{3pt}
\begin{tabular*}{\columnwidth}{@{\extracolsep{\fill}}lcrrrr@{}}
\toprule
Input size & Batch & FS & Fast FS & LAS2-H & Ours \\
\midrule
$672\times376$ & 1 & 234.61 & 11.94 & 3.44 & \textbf{3.38} \\
 & 2 & 456.07 & 23.42 & 4.94 & \textbf{4.87} \\
\midrule
$848\times480$ & 1 & 390.70 & 18.91 & 4.38 & \textbf{4.12} \\
 & 2 & 788.92 & 38.41 & 7.21 & \textbf{6.18} \\
\midrule
$1280\times720$ & 1 & 1,028.34 & 43.33 & 8.12 & \textbf{6.89} \\
 & 2 & 1,717.87 & 89.91 & 15.21 & \textbf{12.83} \\
\bottomrule
\end{tabular*}
\end{table}

\begin{figure}[!t]
\centering
\includegraphics[width=\columnwidth]{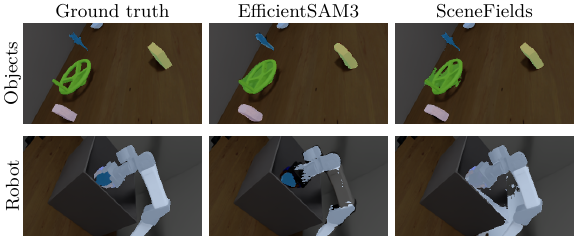}
\caption{Object and robot segmentation on the synthetic examples in
Fig.~\ref{fig:synthetic_stereo_comparison}(a). Ground-truth masks are shown
alongside EfficientSAM3 and SceneFields predictions. Both models receive
identical ground-truth box prompts to isolate mask quality from detection.
Colors identify corresponding instances across columns.}
\label{fig:synthetic_mask_comparison}
\end{figure}

\begin{figure}[!t]
\centering
\includegraphics[width=\columnwidth]{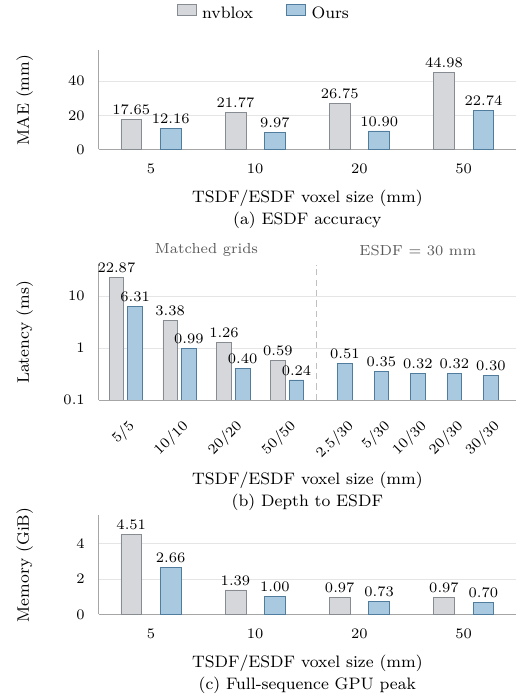}
\caption{ESDF quality and update cost. At matched 5\,mm TSDF and ESDF
resolutions, SceneFields updates $3.6\times$ faster than \nvblox{}, with
lower distance error and GPU process memory. Retaining 5\,mm TSDF geometry
while using a 30\,mm ESDF reduces update time to 0.35\,ms. Panels show
(a) distance MAE at matched resolutions, (b) depth-to-ESDF latency on a
logarithmic scale, and (c) peak GPU process memory, including framework
and evaluation allocations.}
\label{fig:esdf-results}
\end{figure}

\begin{figure}[!t]
\centering
\includegraphics[width=\columnwidth]{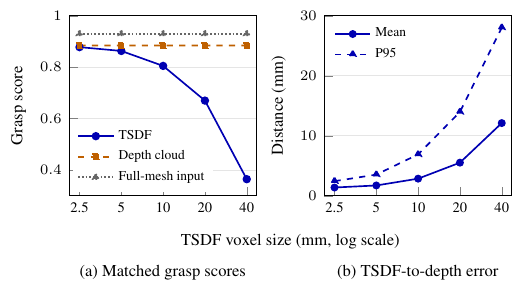}
\caption{Surface sampling and grasp prediction. At 5\,mm TSDF resolution,
grasps predicted from sampled points achieve a mean reference score of
0.863, close to 0.884 for depth-cloud inputs. Sampled points lie 1.71\,mm
from the input depth cloud on average. Panels show (a) top-ten
mesh-discriminator scores for YAM and Robotiq 2F-85 and (b) mean and
95th-percentile sample-to-depth distances. Grasp scores weight objects
equally and exclude inputs with fewer than 100 retained points, so the
matched population can vary with voxel size.}
\label{fig:grasp_voxel_resolution}
\end{figure}

\begin{figure*}[!t]
\centering
\includegraphics[width=\textwidth]{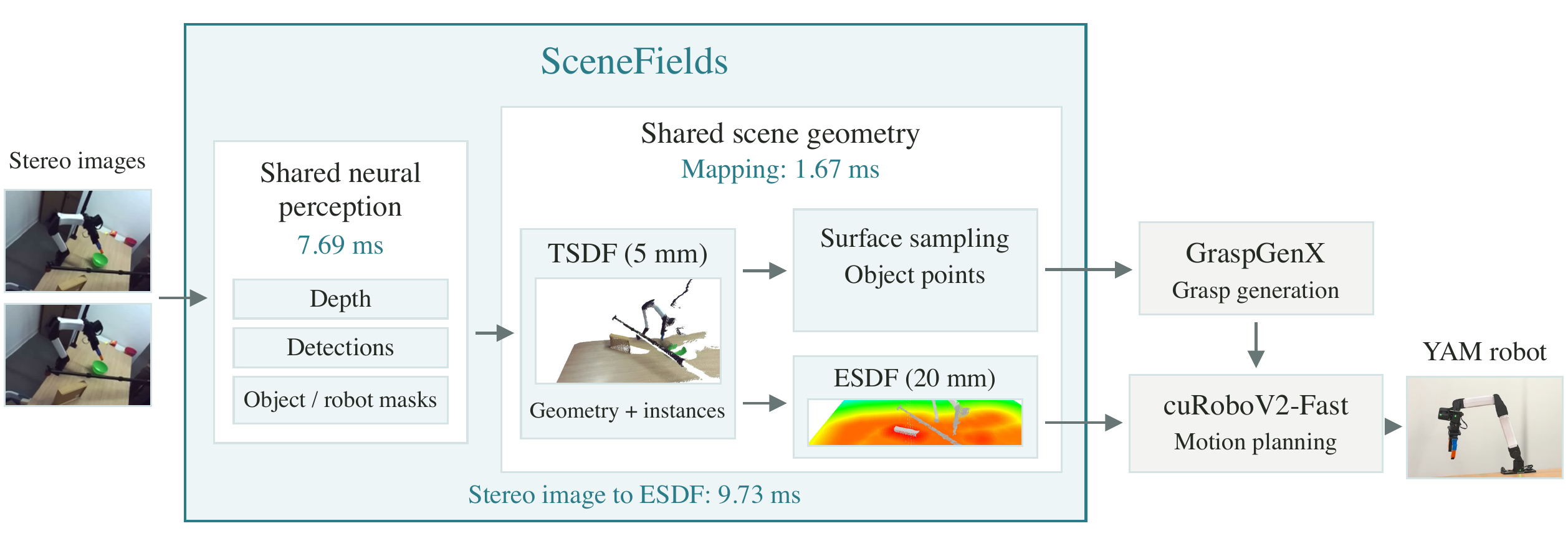}
\caption{SceneFields supplies grasping and motion planning from one shared
map. Stereo depth and instance predictions are fused into a 5\,mm TSDF,
which provides object point clouds to GraspGen-X and a robot-excluded
20\,mm ESDF to cuRoboV2-Fast.}
\label{fig:scenefields_deployment}
\end{figure*}

\begin{figure}[!t]
\centering
\includegraphics[width=\columnwidth]{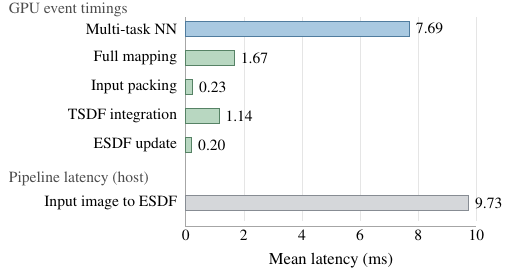}
\caption{Online perception and mapping on RTX 6000 Ada.
Stereo-image-to-ESDF latency averages 9.73\,ms, with neural perception and
mapping averaging 7.69 and 1.67\,ms, respectively. The mapping breakdown
shows packing, TSDF integration, and ESDF updates.}
\label{fig:robot_timing}
\end{figure}

\paragraph{Detection and segmentation}
SceneFields is designed to detect individual objects throughout the scene,
including objects not seen during training, without restricting detection
to a predefined set of categories. On our synthetic scenes, it achieves
37.56\% object detection AP$_{50:95}$ with up to 24 boxes per image. Large
objects remain challenging: the detector sometimes splits a single object
into several detections covering individual parts, producing boxes that
overlap poorly with the full object. To isolate mask quality, we compare
SceneFields and EfficientSAM3~\cite{efficientsam3}
using identical ground-truth boxes. SceneFields reaches 86.45\% object IoU
and 88.98\% robot IoU, improvements of 11.31 and 10.70 percentage points,
respectively (Table~\ref{tab:synthetic_masks}). It also reduces missed
foreground pixels from 6.42\% to 3.21\% for objects and from 16.09\% to
2.58\% for the robot.

\begin{table}[t]
\centering
\caption{Object and robot mask quality (\%) using identical ground-truth
boxes at $848\times480$. IoU and Dice are averaged over instances. Missed
and extra pixels are pooled and normalized by ground-truth and predicted
foreground, respectively. Bold marks the best values.}
\label{tab:synthetic_masks}
\small
\fontfamily{lmr}\selectfont
\setlength{\tabcolsep}{3pt}
\begin{tabular*}{\columnwidth}{@{\extracolsep{\fill}}llrrrr@{}}
\toprule
Class & Method & IoU & Dice & Missed & Extra \\
\midrule
Object & EfficientSAM3 & 75.15 & 84.26 & 6.42 & 9.98 \\
 & Ours & \textbf{86.45} & \textbf{92.08} & \textbf{3.21} & \textbf{6.09} \\
 \midrule
Robot & EfficientSAM3 & 78.28 & 87.46 & 16.09 & \textbf{8.09} \\
 & Ours & \textbf{88.98} & \textbf{94.03} & \textbf{2.58} & 8.79 \\
\bottomrule
\end{tabular*}
\end{table}

At $848\times480$ and batch size one, joint SceneFields inference takes
4.12\,ms, compared with 93.92\,ms for EfficientSAM3~\cite{efficientsam3}
box-prompted mask prediction (Table~\ref{tab:inference_runtime}). Both
workloads process 24 object slots and one robot slot per left image, from
GPU-resident inputs to mask logits. SceneFields receives a projected robot prior;
EfficientSAM3 receives box prompts and encodes each RGB image once at
$1008\times1008$. SceneFields uses FP16 with selected FP32 operations,
while EfficientSAM3 uses an FP32 encoder and FP16 decoder for numerical
stability. Both disable TF32.

\begin{table}[!t]
\centering
\caption{SceneFields and EfficientSAM3 inference latency. Median GPU
latency (ms) on RTX 5090 using TensorRT. SceneFields performs joint stereo,
detection, and mask inference; EfficientSAM3 predicts masks from supplied
boxes. Batch size counts stereo pairs for SceneFields and RGB images for
EfficientSAM3. Bold marks the lowest latency for each configuration.}
\label{tab:inference_runtime}
\small
\begin{tabular*}{\columnwidth}{@{\extracolsep{\fill}}lrrrr@{}}
\toprule
 & \multicolumn{2}{c}{SceneFields} & \multicolumn{2}{c}{EfficientSAM3} \\
\cmidrule(lr){2-3}\cmidrule(lr){4-5}
Input size & Batch 1 & Batch 2 & Batch 1 & Batch 2 \\
\midrule
$672\times376$ & \textbf{3.38} & \textbf{4.87} & 93.48 & 173.56 \\
$848\times480$ & \textbf{4.12} & \textbf{6.18} & 93.92 & 173.96 \\
$1280\times720$ & \textbf{6.89} & \textbf{12.83} & 94.02 & 174.07 \\
\bottomrule
\end{tabular*}
\end{table}

\subsection{ESDF Quality and Update Cost}
\label{sec:esdf_quality}
\label{sec:runtime_evaluation}

We compare SceneFields with \nvblox{} on four synthetic RGB-D sequences
from the Redwood Augmented ICL-NUIM dataset~\cite{choi2015robust,handa2014benchmark},
covering two environments with two camera trajectories each. Both mappers
process identical clean depth frames using ground-truth camera poses. We
evaluate three $2\times2\times2$\,m workspaces per sequence with an 8\,cm
truncation distance. For matched TSDF and ESDF resolutions of 5, 10, 20,
and 50\,mm, we measure distance error against a reference reconstructed at
20\,mm resolution. Timings include integration and ESDF updates after
warm-up, excluding input preparation and initialization.

SceneFields provides faster collision-field updates and lower distance
error than \nvblox{} at every matched resolution tested
(Fig.~\ref{fig:esdf-results}). With both TSDF and ESDF voxels set to 5\,mm,
median depth-to-ESDF latency is 6.31\,ms, compared with 22.87\,ms for
\nvblox{}, a $3.6\times$ speedup. Mean absolute distance error decreases
from 17.65 to 12.16\,mm, while sampled peak GPU process memory falls from
4.51 to 2.66\,GiB.

Choosing the ESDF resolution independently lets SceneFields retain fine
surface geometry while reducing collision-field update cost. With a 5\,mm
TSDF, increasing the ESDF voxel size from 5 to 30\,mm reduces median update
time from 6.31 to 0.35\,ms, an $18.0\times$ speedup. With the ESDF fixed at
30\,mm, update times remain within 0.30--0.51\,ms across TSDF voxel sizes
of 2.5--30\,mm. The 5/30\,mm configuration has 27.77\,mm MAE, measured on
a different valid-point population from the matched 5\,mm comparison.
Finer TSDF geometry does not necessarily improve the coarse field: the
2.5/30\,mm configuration has 38.77\,mm MAE. These mean errors characterize
the tradeoff but do not establish a safe clearance margin.

\subsection{Surface Sampling Accuracy}
\label{sec:surface_sampling_accuracy}

We evaluate how TSDF voxel size affects sampled object geometry and the
resulting grasp predictions. Using ideal masked depth from two views, we
reconstruct 100 isolated objects at camera distances of 0.5--1.0\,m,
varying voxel size from 2.5 to 40\,mm. Each reconstruction draws 3,500
candidate points using the sampler in Section~\ref{sec:feature-queries},
with truncation distance $\mu=2v_t$ and minimum voxel weight 0.1. We first
assess surface fidelity, then compare grasp predictions from TSDF,
depth-cloud, and full-mesh inputs.

\begin{figure}[!t]
\centering
\includegraphics[width=\columnwidth]{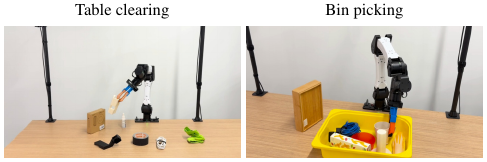}
\caption{Real-robot manipulation with SceneFields. A YAM robot performs
table clearing (left) and bin picking (right), using object geometry and
collision fields derived from a single stereo camera.}
\label{fig:real_robot_pick_place}
\end{figure}

\paragraph{Surface fidelity}
At 5\,mm TSDF resolution, sampled object points lie 1.11\,mm from the
reference mesh on average, while covering 94.3\% of the visible surface
within 5\,mm (Table~\ref{tab:surface_sampling}). The shared map therefore
supplies object point clouds with mean geometric error below the voxel
spacing. Reducing voxel size to 2.5\,mm improves mean mesh distance to
0.75\,mm and coverage to 97.0\%. Coarsening to 40\,mm increases distance
to 11.57\,mm and reduces coverage to 29.6\%. Distance to the input depth
cloud follows the same trend (Fig.~\ref{fig:grasp_voxel_resolution}b).
These results favor retaining fine TSDF geometry for object surface
extraction, with a 5\,mm grid preserving most of the visible surface at low
mean geometric error.

\begin{table}[t]
\centering
\caption{TSDF surface sampling accuracy. At 5\,mm resolution, mean mesh
distance is 1.11\,mm with 94.3\% visible-surface coverage within 5\,mm.}
\label{tab:surface_sampling}
\small
\setlength{\tabcolsep}{3pt}
\begin{tabular}{@{}crrr@{}}
\toprule
$v_t$ (mm) & Depth distance & Mesh distance & Coverage (\%) \\
 & Mean / P95 & Mean / P95 & 5 / 10\,mm \\
\midrule
2.5 & 1.37 / 2.43 & 0.75 / 1.76 & 97.0 / 99.5 \\
5  & 1.71 / 3.53 & 1.11 / 2.90  & 94.3 / 98.9 \\
10 & 2.85 / 6.89 & 2.28 / 6.32  & 81.3 / 94.9 \\
20 & 5.52 / 13.97 & 4.94 / 13.46 & 56.8 / 79.8 \\
40 & 12.12 / 28.02 & 11.57 / 27.64 & 29.6 / 50.6 \\
\bottomrule
\end{tabular}
\end{table}

\paragraph{Grasp prediction}
We compare GraspGen-X predictions for YAM and Robotiq
2F-85~\cite{graspgenx2026} using matched objects, grippers, camera distances,
and views. Each input's top ten ranked proposals are evaluated against an
independent full-mesh reference. Across 3,600 matched cases, 5\,mm TSDF
samples achieve a mean score of 0.863, close to 0.884 for depth-cloud
inputs, compared with 0.930 for full-mesh inputs
(Fig.~\ref{fig:grasp_voxel_resolution}a). Refining the TSDF to 2.5\,mm
raises the score to 0.878, while coarsening to 40\,mm reduces it to 0.364,
highlighting the value of fine geometry for grasp prediction.

\subsection{Real-Robot Grasping and Pick-and-Drop}
\label{sec:manipulation_evaluation}

We demonstrate pick-and-drop with an I2RT YAM robot transferring objects
from tabletop clutter into a bin (Fig.~\ref{fig:real_robot_pick_place}).
The system uses one $672\times376$ stereo camera configured at 100\,Hz,
a 5\,mm TSDF, and a 20\,mm ESDF on an RTX 6000 Ada.
The shared map provides object point clouds to GraspGen-X and
robot-excluded collision distances to cuRoboV2-Fast~\cite{curobov2fast2026}
(Fig.~\ref{fig:scenefields_deployment}).

During robot operation, SceneFields produces a dense collision distance
field in an average of 9.73\,ms from available stereo images
(Fig.~\ref{fig:robot_timing}). Neural perception and mapping average 7.69
and 1.67\,ms, respectively, with component timings measured over 52,532
frames across eight runs. The total latency includes preprocessing and
pipeline handoffs but excludes image exposure and frame waiting. These
measurements capture the deployed pipeline, complementing the isolated
network timings in Table~\ref{tab:inference_runtime}.

Across 53 completed object-transfer cycles, mean cycle time is 5.93\,s,
including 3.75\,s of arm motion and 1.53\,s of gripper operation. This
timing covers planning, execution, and processing waits through object
release, excluding earlier failed attempts and subsequent return-home
motions. These runs demonstrate how shared scene geometry supports grasp
generation and collision-aware motion planning during physical manipulation.

\section{Discussion}
\label{sec:discussion}

The perception results show that a compact shared network can balance
prediction quality and computational cost for manipulation. SceneFields
produces depth, object detections, and object and robot masks with a joint
inference time comparable to LAS2-H's stereo estimation alone. On our
synthetic benchmark, mean depth error is within 1.37\,mm of LAS2-H, while
box-prompted segmentation improves over EfficientSAM3 for both objects and
the robot. This balance is achieved with a 12-million-parameter model
trained from scratch using commercially usable data.

The mapping results show that fine object geometry and fast collision-field
updates can share one reconstruction. SceneFields retains a fine TSDF for
grasp prediction while choosing the ESDF resolution independently for motion
planning. Fine TSDF samples approach depth-cloud grasp scores, while coarser
ESDFs reduce update cost at the expense of distance accuracy. This flexibility
allows surface detail and collision-field resolution to be chosen according
to each task's requirements, without maintaining separate maps.

The real-robot deployment demonstrates how unified perception and mapping
support a complete manipulation system. SceneFields supplies object geometry
to GraspGen-X and collision fields to cuRoboV2-Fast, with an average
image-to-ESDF latency of 9.73\,ms. The 53 completed object transfers
demonstrate the use of these shared outputs during physical manipulation.

SceneFields has three main limitations. Instance identities can be
inconsistent across camera views, particularly when objects are occluded or
look similar. The detector can also split large objects into multiple
detections instead of identifying the whole object. Stereo depth accuracy
remains below that of the dedicated baselines. Future work will focus on
improving consistency across views, detecting complete objects, and reducing
stereo error.

\balance
\bibliographystyle{IEEEtran}
\bibliography{references}
\end{document}